\documentclass[letterpaper]{article} 
\usepackage{aaai2027}  
\usepackage[hyphens]{url}  
\usepackage{graphicx} 
\usepackage{natbib}  
\usepackage{caption} 
\usepackage{algorithm}
\usepackage{algorithmic}

\usepackage{newfloat}
\usepackage{listings}
\DeclareCaptionStyle{ruled}{labelfont=normalfont,labelsep=colon,strut=off} 
\floatstyle{ruled}
\newfloat{listing}{tb}{lst}{}
\floatname{listing}{Listing}

\usepackage{booktabs}
\usepackage{amsmath}   
\usepackage{amssymb}   
\usepackage{mathtools}  
\usepackage{bm}         
\usepackage{multirow}
\usepackage{subcaption}
\usepackage{xcolor} 
\usepackage{colortbl} 
\usepackage{makecell}

\title{STS-CD: Spatio-Temporal Semantic Causal Deconfounding for UAV Tracking}
\author{
    Rui Yao\textsuperscript{\rm 1,2,3},
    Qiuli Fan\textsuperscript{\rm 1,2,3},
    Hancheng Zhu\textsuperscript{\rm 1,2,3}\corresponding, 
    Kunyang Sun\textsuperscript{\rm 1,2,3},
    Xixi Li\textsuperscript{\rm 1,2,3},
    Jiaqi Zhao\textsuperscript{\rm 1,2,3}, \\
    Yong Zhou\textsuperscript{\rm 1,2,3}
}
\affiliations{
    \textsuperscript{\rm 1}School of Computer Science and Technology / 
    School of Artificial Intelligence, China University of Mining and Technology, Xuzhou 221116, China\\
    \textsuperscript{\rm 2}Mine Digitization Engineering Research Center of the Ministry of Education, Xuzhou 221116, China\\
    \textsuperscript{\rm 3}Jiangsu Provincial Industrial Technology Engineering Center for Intelligent Sensing and Emergency IoT in \\ Underground Space, Xuzhou 221116, China\\
}

\begin{document}

\maketitle

\begin{abstract}
In Unmanned Aerial Vehicle (UAV) object tracking, similar distractors, complex backgrounds, and target appearance variations can cause models to produce semantically correct but identity-incorrect matches, leading to target switching and persistent drift. Existing methods primarily rely on visual correlations between templates and search regions for target matching, making it difficult to consistently preserve target instance identity when visual evidence is weak and similar candidates are present. This paper revisits identity confusion in UAV tracking from a causal perspective and proposes a Spatio-Temporal Semantic Causal Deconfounding framework (STS-CD). We construct a causal graph to characterize how current-frame confounders affect target identity preservation and analyze the temporal propagation of residual non-target information in historical states. Based on this analysis, we propose a Spatially Calibrated Semantic Module (SCSM), which constructs a spatially calibrated semantic mediator to reduce the influence of non-target information. We also design a Causal Decoupling Prompt Generator (CDPG) to mitigate the accumulation of residual non-target information in historical representations. Experiments on multiple UAV tracking benchmarks demonstrate that STS-CD achieves competitive performance and improves robustness to similar distractors.
\end{abstract}

\begin{links}
    \link{Code}{https://github.com/qqqq-lll/STS-CD}
\end{links}

\section{Introduction}
With the widespread applications of Unmanned Aerial Vehicle (UAV) platforms in aerial photography \cite{bonatti2019aerial}, traffic patrol \cite{karaduman2019uav}, and emergency rescue \cite{li2024tatrack}, UAV object tracking has attracted increasing attention from researchers. In UAV tracking, targets are located in open and complex environments, facing not only the challenge of small object tracking but also frequent interference from adjacent objects of the same category, complex backgrounds, and unstable spatial relationships \cite{zhang2025dlst,liang2026spatial}. When multiple candidate targets share similar appearances and semantic attributes, trackers may localize semantically correct but identity-incorrect objects, resulting in target switching and persistent drift. Therefore, the key challenge of UAV object tracking lies not only in locating targets in complex scenes but also in maintaining target instance identity under weak visual evidence and similar candidate interference.

\begin{figure}[t]
\centering
\includegraphics[width=1.0\columnwidth]{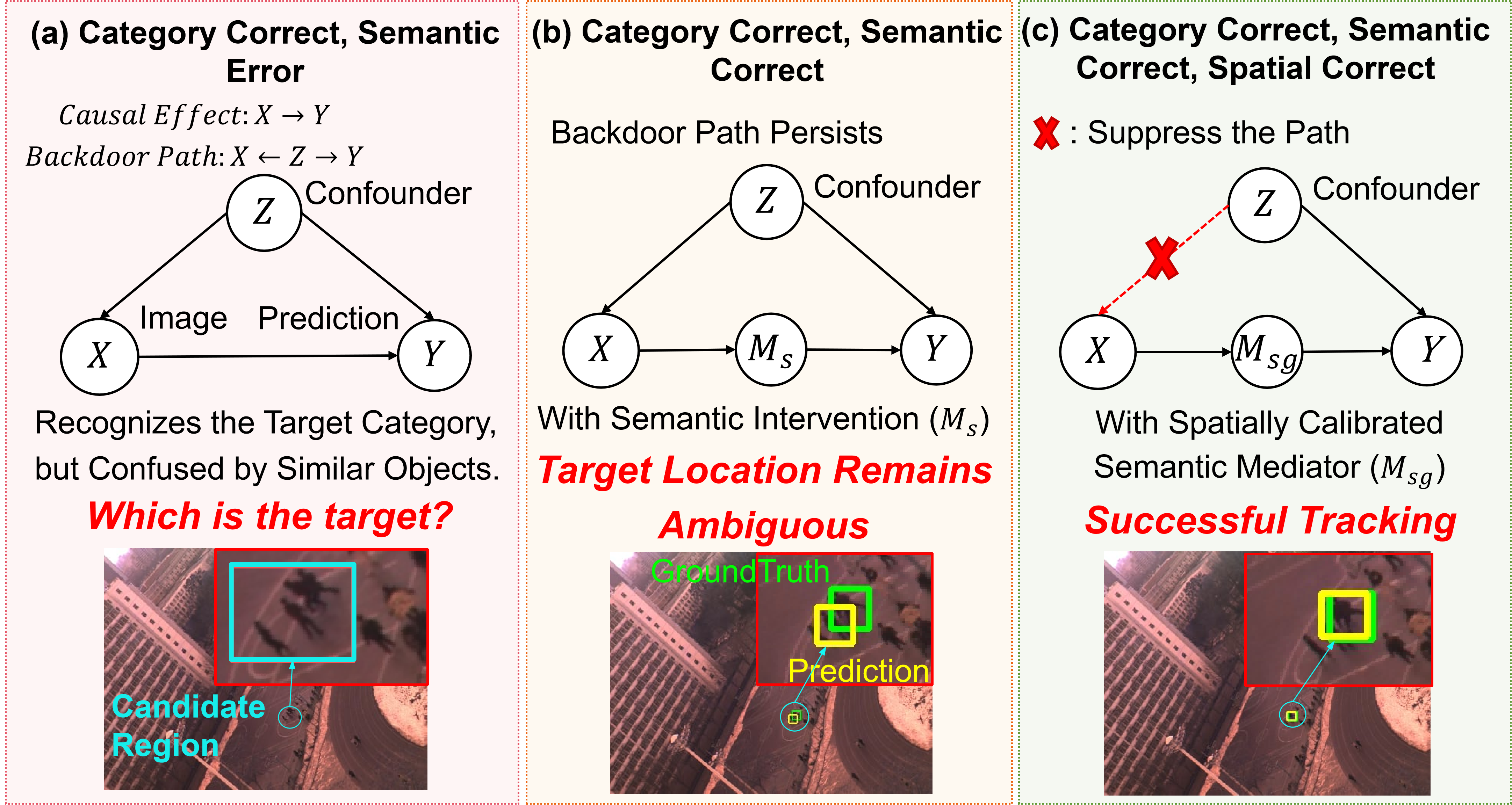}
\caption{Challenges in UAV tracking. (a) Visual correlation-based methods fail under distractors. (b) A single semantic mediator causes tracking drift. (c) Spatially calibrated semantic mediation alleviates identity confusion.}
\label{fig:1}
\end{figure}

To address the above issues, existing methods usually improve tracking performance by enhancing target representations \cite{cao2022tctrack,yang2026eatrack} or exploiting historical information \cite{li2020autotrack,yuan2024mttrack}. However, these methods inherently rely on visual correlations between templates and search regions for matching. When target identity has unstable associations with backgrounds, similar objects, and spatial positions, models may exploit non-target factors that frequently co-occur during training as shortcuts for localization. Although enhanced features can improve matching responses, they cannot guarantee that models learn target information, and thus identity confusion may still occur when backgrounds or candidate relationships change.

In essence, the identity preservation problem in UAV object tracking lies in whether models can distinguish stable factors that reflect target identity from non-target factors. Therefore, analyzing their interactions from a causal perspective provides a more interpretable modeling approach for understanding target identity confusion. As shown in Fig.~\ref{fig:1}(a), latent semantic, contextual, and spatial factors may introduce non-essential associations between visual observations and tracking predictions. Since these confounding factors are usually unobservable, they are difficult to directly eliminate through back-door adjustment \cite{pearl2016primer}. Inspired by the idea of front-door adjustment \cite{pearl2018bookofwhy,yang2023deconfounded,liu2025ceres}, we introduce a semantic mediator to establish a stable information transmission path. Furthermore, as shown in Fig.~\ref{fig:1}(b) and (c), target-related semantics alone remain insufficient for distinguishing similar targets. Therefore, we incorporate spatial priors to construct a spatially calibrated semantic mediator for alleviating identity confusion caused by similar targets.

Based on the above analysis, we propose the Spatially Calibrated Semantic Module (SCSM), which explicitly constructs a spatially calibrated semantic mediator to alleviate target identity confusion in the current frame. However, visual tracking is a temporal decision process, and single-frame modeling remains insufficient to fully address residual non-target information, which may accumulate and propagate in historical states. To this end, we further propose the Spatio-Temporal Semantic Causal Deconfounding framework (STS-CD) and design the Causal Decoupling Prompt Generator (CDPG), which models target information and non-target factors through a target and non-target dual-path structure and alleviates identity confusion in historical states through causal decoupling loss. Experimental results demonstrate that STS-CD achieves competitive performance on both multispectral and RGB UAV tracking datasets and exhibits more stable localization ability in scenarios with similar targets and complex backgrounds.
\begin{itemize}
\item We revisit the identity confusion problem in UAV tracking from a causal perspective and propose STS-CD.
\item We propose SCSM, which constructs a spatially calibrated semantic mediator through a fixed spatial prior to alleviate semantic and spatial confusion.
\item Based on SCSM, we design CDPG to alleviate accumulating residual non-target information in historical states.
\item Extensive experiments validate the effectiveness of STS-CD in multispectral and RGB UAV tracking scenarios.
\end{itemize}

\section{Related Work}
\subsection{Visual Correlation-based UAV Tracking}
Deep learning has advanced UAV tracking from Siamese networks  \cite{cao2021siamapn,cao2022tctrack,jiang2025siamdsf} to Transformer-based methods \cite{Chen_2023_TPAMI,ye2022ostrack,zhou2025dsatrack} and multimodal fusion paradigms \cite{Qin_2025_CVPR}. Existing methods learn representations through visual correlations between templates and search regions, and improve performance via feature interaction, semantic modeling, and template updates. For example, SiamRPN \cite{Li_2018_CVPR} employs cross-correlation for similarity matching, and DSATrack \cite{zhou2025dsatrack} further enhances semantic association capability. However, these methods rely on visual correlations and may produce semantically correct but identity-incorrect results in scenarios with similar targets and complex backgrounds. Due to the lack of distinction between identity information and incidental correlation factors, identity confusion remains a challenge.
\begin{figure}[t]
\centering
\includegraphics[width=0.9\linewidth]{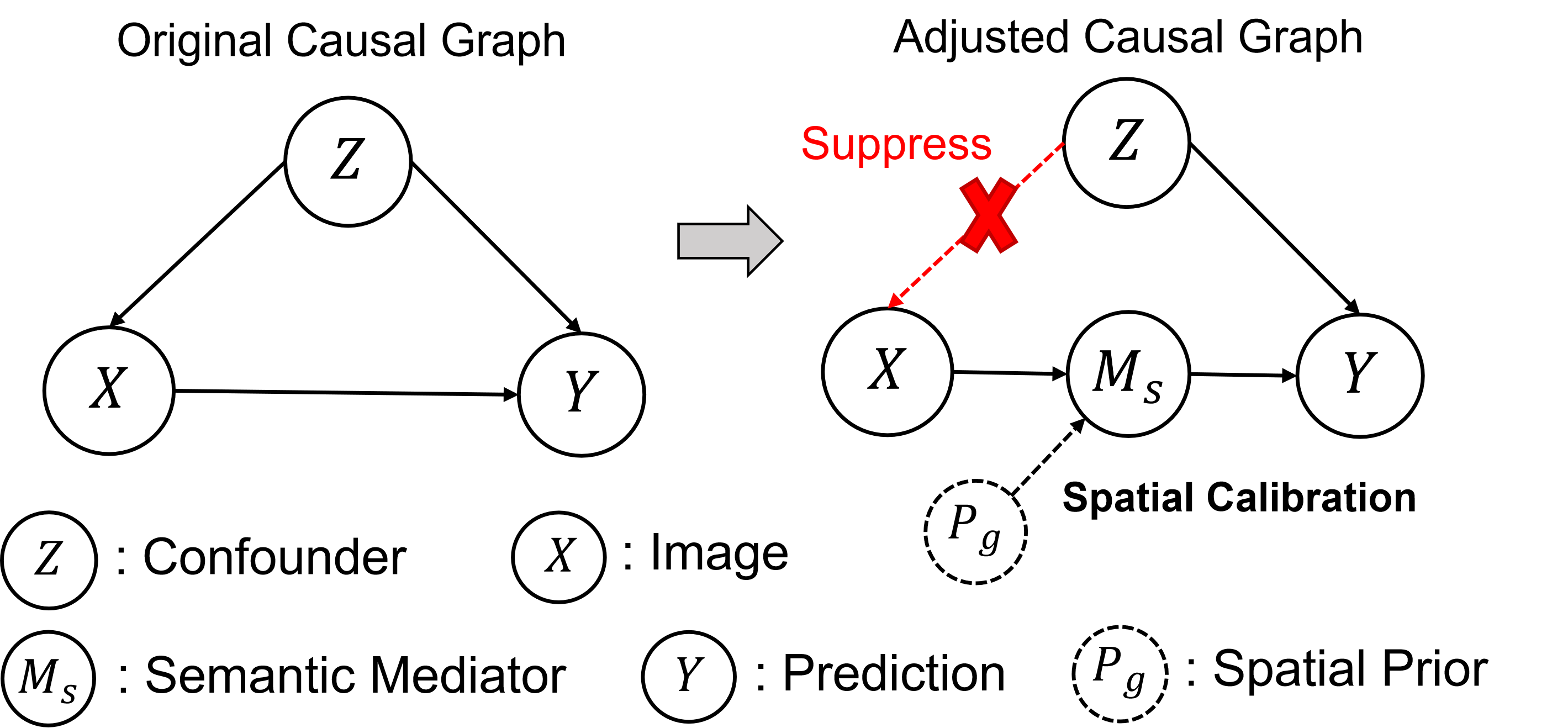}
\caption{Causal Graph for Frame-level Confounding.}
\label{fig:2}
\end{figure}
\subsection{Causal Representation Learning in Visual Tasks}
Causal representation learning alleviates identity confusion in visual tasks by modeling causal relationships among variables, and has been applied to image captioning \cite{liu2022ciic}, object detection \cite{li2025cauvis}, video question answering \cite{zang2023discovering}, and autonomous driving \cite{tang2026causalvad}. \cite{yang2023deconfounded} and \cite{liu2022ciic} alleviate confounding effects between visual and language factors through front-door or back-door adjustment, and \cite{liu2025ceres} combines front-door and back-door adjustments to achieve visual debiasing in video object segmentation through semantic mediators. However, existing methods usually rely on observable confounding variables or predefined semantic spaces, while identity confusion in UAV object tracking originates from the implicit coupling between semantic similarity and spatial relationships. Moreover, causal mediator mechanisms for instance identity preservation in continuous object tracking remain underexplored.

\begin{figure*}[t]
\centering
\includegraphics[width=1.0\textwidth]{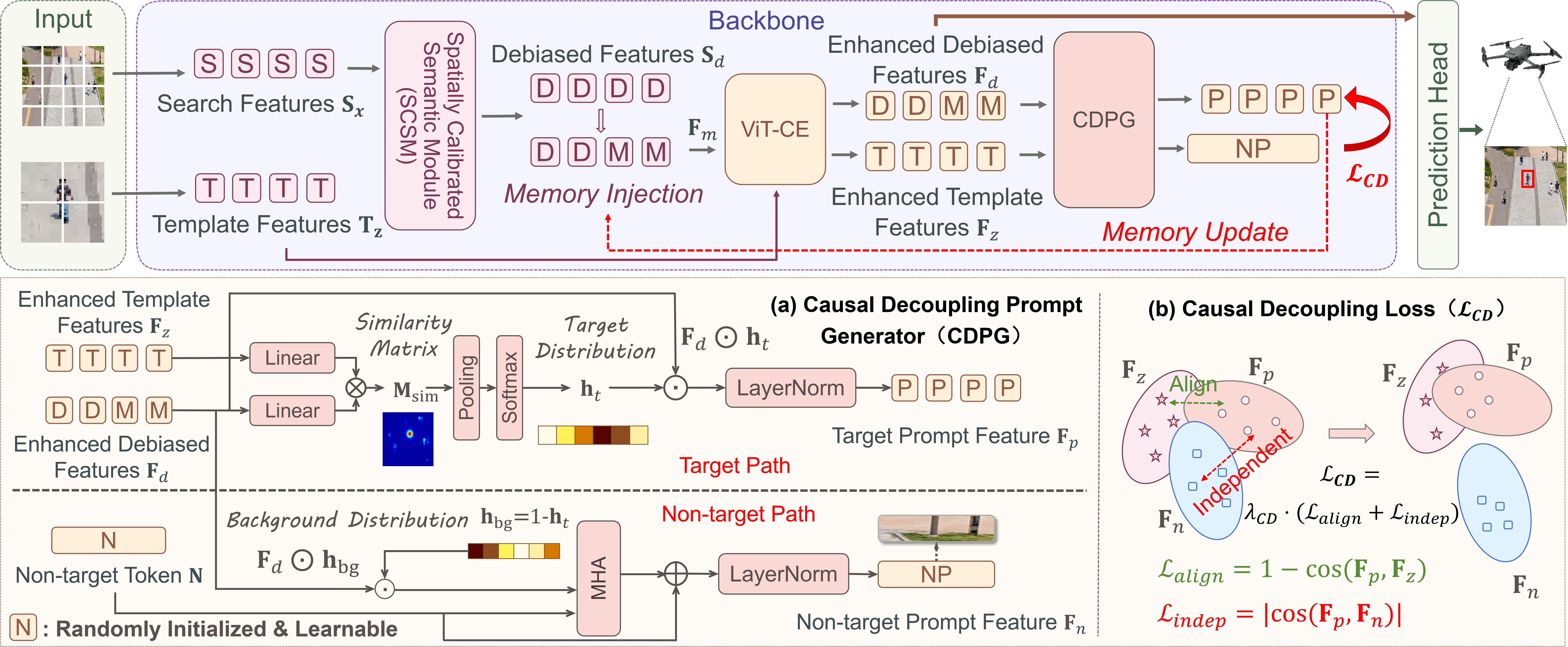}
\caption{Overall architecture of proposed STS-CD framework. The Spatially Calibrated Semantic Module (SCSM) first performs spatial-semantic calibration on input tokens, and then the Causal Decoupling Prompt Generator (CDPG) further decouples target causal information and temporal non-target factors through a memory update mechanism. (a) Detailed structure of CDPG. (b) Illustration of causal decoupling loss. Note that the adjustment within each module is performed on single frames.}
\label{fig:3}
\end{figure*}
\subsection{Temporal Information Modeling for UAV Tracking}
To improve long-term tracking robustness, existing methods usually model historical target information through historical template updates, memory mechanisms, and temporal feature fusion to alleviate issues such as occlusion and appearance variations. TCTrack \cite{cao2022tctrack}, ODTrack \cite{zheng2024odtrack}, and MambaLCT \cite{li2025mambalct} improve target state estimation from the perspectives of temporal dependency, target token propagation, and long-term temporal context modeling, respectively. However, these methods usually assume that historical information is reliable and overlook the accumulation and propagation of residual non-target information in historical states. Therefore, this paper further alleviates the temporal propagation of residual non-target information to maintain long-term target identity consistency.
\section{Causal Perspective on UAV Tracking}
Identity confusion in UAV object tracking originates from the difficulty of distinguishing target identity-related information from non-target factors. When multiple candidate targets share similar appearances and semantic attributes, models may rely on statistical correlations from backgrounds and categories for matching, resulting in target switching and persistent drift. To analyze this problem, we construct a causal graph to describe the formation of target identity confusion, and leverage causal insights to guide module design instead of enforcing strict front-door assumptions. Furthermore, we analyze the temporal propagation of residual non-target information in historical representations and alleviate long-term interference accumulation through decoupled modeling of target and non-target information.
\subsection{Semantic Confounding and Spatial Calibration}
As shown in Fig.~\ref{fig:2}, $Z$ introduces a backdoor path $X\leftarrow Z\rightarrow Y$ between $X$ and $Y$, causing the conventional learning objective $P(Y|X)$ to contain both target-related information and non-target associations. To alleviate the influence of confounding factors, this paper follows the idea of front-door adjustment, which ``mitigates confounding through intermediate mechanisms'', and introduces the semantic mediator $M_s$ to extract target-related semantics. Furthermore, the spatial prior $P_g$ is utilized for instance-level position calibration, and its intervention form is approximately represented as:
\begin{equation}
P(Y|\operatorname{do}(X)) \approx \sum_{\hat M_s} P(\hat M_s|X,P_g)\,P(Y|\hat M_s),
\end{equation}
where $\hat M_s$ represents the spatially calibrated semantic mediator constrained by the spatial prior. The above analysis indicates that stable target tracking should not overly rely on raw visual observations, but should first extract target-related information through the semantic mediator. Furthermore, the spatial prior constrains the semantic mediator, alleviating semantic confusion and reducing instance-level localization ambiguity caused by similar targets. The implementation is introduced through the \textbf{SCSM}.
\subsection{Temporal Confounding Propagation}
To describe the temporal confounding propagation process, we divide historical representations into target factors $\mathcal{P}$ and temporal non-target factors $\mathcal{N}$, and assume their independence, \emph{i.e.}, $\mathcal{P} \perp\!\!\!\perp \mathcal{N}$. Ideally, target representations should be mainly determined by $\mathcal{P}$. However, residual interference in historical information may lead models to learn non-target associations. Therefore, temporal modeling requires further decoupling of target information and non-target factors, enabling the target representation $\mathbf{X}_{\mathrm{clean}}$ to satisfy $\mathbf{X}_{\mathrm{clean}} \perp\!\!\!\perp \mathcal{N}$, thereby reducing the influence of temporal interference on target representations and alleviating residual information propagation \cite{chen2026robustvisrag}. The specific implementation is introduced in the \textbf{CDPG}.

Based on the analysis, we argue that the identity preservation problem in UAV object tracking involves two challenges:
(1) Identity ambiguity caused by semantic confusion and spatial relationships in the current frame. (2) Temporal confounding propagation caused by the accumulation of residual non-target information during cross-frame propagation.
\section{Method}
\subsection{Overview}
Based on the above causal analysis, we propose the Spatio-Temporal Semantic Causal Deconfounding framework (STS-CD), whose overall structure is shown in Fig.~\ref{fig:3}. The model first encodes the template and multi-frame search regions into tokens and generates debiased features through the Spatially Calibrated Semantic Module (SCSM). Subsequently, the Memory Injection module integrates historical target prompts into the feature stream, and ViT-CE is employed to enhance the debiased features. Then, the Causal Decoupling Prompt Generator (CDPG) updates target prompts through a target and non-target dual-path structure and maintains the Memory Bank to alleviate temporal interference propagation. Finally, the enhanced debiased features are used for target classification and bounding box regression.
\subsection{Spatially Calibrated Semantic Module (SCSM)}
\begin{figure}[t]
\centering
\includegraphics[width=1.0\columnwidth]{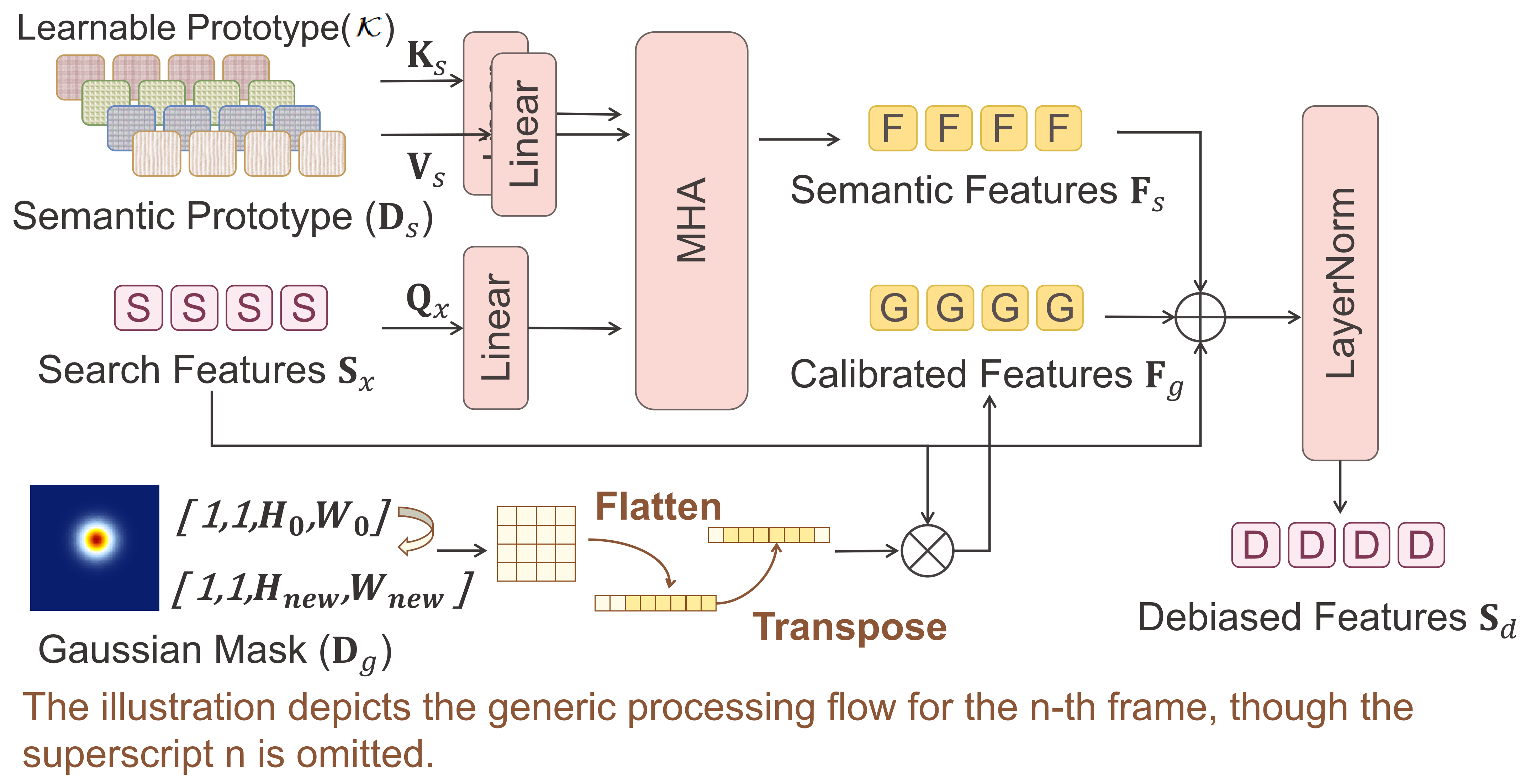}
\caption{Overall structure of the Spatially Calibrated Semantic Module (SCSM). The module constructs a spatially calibrated semantic mediator in the network to achieve spatially calibrated semantic adjustment of single-frame features.}
\label{fig:4}
\end{figure}

To implement the spatially calibrated semantic mediator in Eq.~(1) within the network, we design the Spatially Calibrated Semantic Module (SCSM), as shown in Fig.~\ref{fig:4}. SCSM processes the search tokens of each frame separately.
\paragraph{Semantic Mediator Construction}
In the network implementation, we construct a learnable semantic prototype dictionary $\mathbf{D}_s\in\mathbb{R}^{\mathcal{K}\times C}$, where $\mathcal{K}$ and $C$ denote the number of semantic prototypes and the feature dimension, respectively. For the search features of the $n$-th frame $\mathbf{S}_x^{(n)}\in\mathbb{R}^{B\times L_s\times C}$ ($L_s$ denotes the number of spatial tokens), the query matrix $\mathbf{Q}_x^{(n)}$ is obtained through linear projection, and $\mathbf{D}_s$ is mapped into the key and value matrices $\mathbf{K}_s$ and $\mathbf{V}_s$. Subsequently, multi-head cross-attention is employed to compute the correlation between search features and semantic prototypes, obtaining the semantic features $\mathbf{F}_s^{(n)}\in\mathbb{R}^{B\times L_s \times C}$:
\begin{equation}
\begin{split}
\mathbf{Q}_x^{(n)} &= \mathbf{S}_x^{(n)} \mathbf{W}_q,\quad \mathbf{K}_s = \mathbf{D}_s \mathbf{W}_k,\quad \mathbf{V}_s = \mathbf{D}_s \mathbf{W}_v, \\
\mathbf{F}_s^{(n)} &= \operatorname{MHA}(\mathbf{Q}_x^{(n)},\ \mathbf{K}_s,\ \mathbf{V}_s),
\end{split}
\label{eq:scsm_semantic}
\end{equation}
where $\mathbf{W}_q,\mathbf{W}_k,\mathbf{W}_v$ are learnable matrices. Through semantic prototype interaction, $\mathbf{F}_s^{(n)}$ can aggregate target semantic information and reduce the dependence of the model on non-target factors, such as background textures.
\paragraph{Spatial Prior Calibration}
Since semantic responses may be highly similar among targets of the same category, we introduce a fixed center spatial prior for calibration. Specifically, a coordinate system with the center position as the origin is established in the feature space, and a Gaussian mask $\mathbf{D}_g\in\mathbb{R}^{1\times1\times H_o\times W_o}$ is generated according to the position distance. $\mathbf{D}_g$ does not participate in gradient updates.

During the forward propagation, $\mathbf{D}_g$ is bilinearly interpolated according to the resolution of the current search features and flattened into token-level spatial weights $\mathbf{D}_g'\in\mathbb{R}^{1\times L_s\times1}$. Then, the spatial prior is applied to the search tokens of the $n$-th frame through channel-wise broadcasting, obtaining the calibrated features $\mathbf{F}_g^{(n)}\in\mathbb{R}^{B\times L_s\times C}$:
\begin{equation}
\mathbf{F}_g^{(n)}=\mathbf{S}_x^{(n)}\odot \mathbf{D}_g',
\label{eq:scsm_spatial_feat}
\end{equation}
where $\odot$ denotes element-wise multiplication along the spatial dimension. Note that all $\odot$ operations in the following represent element-wise multiplication along the spatial dimension with broadcasting along the channel dimension, which is omitted here for brevity.

This process transforms the spatial prior $P_g$ in the causal graph into the spatially calibrated representation $\mathbf{F}_g^{(n)}$ in the network, introducing geometric constraints. To fuse visual, semantic, and spatial information, residual fusion obtains the debiased search features $\mathbf{S}_d^{(n)}$ of the $n$-th frame:
\begin{equation}
\mathbf{S}_d^{(n)}
=\operatorname{LayerNorm}(\mathbf{S}_x^{(n)}+\mathbf{F}_s^{(n)}+\mathbf{F}_g^{(n)})\in\mathbb{R}^{B\times L_s\times C},
\label{eq:4}
\end{equation}
where the residual term $\mathbf{S}_x^{(n)}$ preserves the original visual evidence, $\mathbf{F}_s^{(n)}$ provides target-related semantic information, and $\mathbf{F}_g^{(n)}$ introduces instance-level position constraints. The residual fusion can be viewed as a tractable expectation-based approximation of the $\hat{M}_s$.

Next, all $\mathbf{S}_d^{(n)}$ of different frames are concatenated along the token dimension to obtain $\mathbf{S}_d\in\mathbb{R}^{B\times L_x\times C}$, where $L_x = N_s \cdot L_s$ denotes the total number of tokens across multi-frame search regions, with $N_s$ being the number of frames. Subsequently, the Memory Injection module injects historical target prompts into the second half channels of $\mathbf{S}_d$, and jointly inputs them with template features into ViT-CE for feature enhancement, obtaining the enhanced debiased features $\mathbf{F}_d$. These features are used for target classification and bounding box regression, while also being fed into CDPG to generate target prompts and update the memory bank, providing temporal priors for subsequent frames.

\subsection{Causal Decoupling Prompt Generator (CDPG)}
Although SCSM alleviates semantic and spatial confusion in single-frame features, various non-target factors may still accumulate over time and gradually affect target representations during continuous tracking. Therefore, we propose the Causal Decoupling Prompt Generator (CDPG), which extracts target-consistent prompts and non-target interference information through target and non-target dual paths, respectively. The generated target prompts are stored in the Memory Bank to provide temporal priors for subsequent frames.
\paragraph{Target Path}
As shown in Fig.~\ref{fig:3}(a), CDPG first projects the template features $\mathbf{F}_z\in\mathbb{R}^{B\times L_z\times C}$ enhanced by ViT-CE and the enhanced debiased features of the $n$-th frame $\mathbf{F}_d^{(n)}\in\mathbb{R}^{B\times L_s\times C}$ into the key matrix $\mathbf{K}_z$ and query matrix $\mathbf{Q}_d^{(n)}$ through linear projection, respectively. The target similarity matrix $\mathbf{M}_{\mathrm{sim}}^{(n)} \in \mathbb{R}^{B \times L_s \times L_z}$ is calculated as:
\begin{equation}
\begin{split}
\mathbf{Q}_d^{(n)}=\mathbf{F}_d^{(n)}\mathbf{W}_q',
\mathbf{K}_z=\mathbf{F}_z\mathbf{W}_k',\
\mathbf{M}_{\mathrm{sim}}^{(n)} = \frac{\mathbf{Q}_d^{(n)}\mathbf{K}_z^\top}{\sqrt{C}},
\end{split}
\end{equation}
where $\mathbf{W}_q',\mathbf{W}_k'$ are learnable projection matrices.

Subsequently, $\mathbf{M}_{\mathrm{sim}}^{(n)}$ is average-pooled along the template dimension and softmax-normalized to obtain the target spatial response distribution $\mathbf{h}_t^{(n)} \in \mathbb{R}^{B \times L_s \times 1}$. Then, the response distribution and $\mathbf{F}_d^{(n)}$ are multiplied along the spatial dimension to obtain the target features $\mathbf{F}_{\mathrm{target}}^{(n)}$:
\begin{equation}
\begin{split}
\mathbf{F}_{\mathrm{target}}^{(n)} &= \mathbf{F}_d^{(n)} \odot \mathbf{h}_t^{(n)}\in\mathbb{R}^{B\times L_s \times C}.
\end{split}
\end{equation}
Finally, $\mathbf{F}_{\mathrm{target}}^{(n)}$ is aggregated along the spatial token dimension and processed by layer normalization to obtain the target prompt feature $\mathbf{F}_p^{(n)}\in\mathbb{R}^{B\times 1\times C}$.
\paragraph{Non-target Path}
The non-target path first constructs a background interference response distribution using the complement of $\mathbf{h}_t^{(n)}$, and multiplies it with $\mathbf{F}_d^{(n)}$ along the spatial dimension to obtain background interference feature $\mathbf{N}_{\mathrm{bg}}^{(n)}$:
\begin{equation}
\mathbf{h}_{\mathrm{bg}}^{(n)} = 1-\mathbf{h}_t^{(n)},\quad \mathbf{N}_{\mathrm{bg}}^{(n)} = \mathbf{F}_d^{(n)} \odot \mathbf{h}_{\mathrm{bg}}^{(n)}.
\end{equation}
Subsequently, the learnable non-target token $\mathbf{N}\in\mathbb{R}^{1\times 1\times C}$ is expanded along the batch dimension to $\mathbf{N}'\in\mathbb{R}^{B\times1\times C}$ ($\mathbf{N}$ absorbs non-target confounding through parameter-level progressive optimization). Taking $\mathbf{N}'$ as the query matrix and $\mathbf{N}_{\mathrm{bg}}^{(n)}$ as the key and value matrices, multi-head cross-attention is applied to aggregate non-target information. The non-target representation $\mathbf{F}_{n}^{(n)}\in\mathbb{R}^{B\times1\times C}$ is obtained through residual connection and layer normalization:
\begin{equation}
\begin{split}
\mathbf{A}_{n}^{(n)}
&=
\operatorname{MHA}
(
\mathbf{N}',
\mathbf{N}_{\mathrm{bg}}^{(n)},
\mathbf{N}_{\mathrm{bg}}^{(n)}
),\\
\mathbf{F}_{n}^{(n)}
&=
\operatorname{LayerNorm}
(
\mathbf{N}'
+
\mathbf{A}_{n}^{(n)}
),
\end{split}
\end{equation}
where $\mathbf{A}_{n}^{(n)}$ is an intermediate variable. Finally, CDPG outputs the target prompt feature $\mathbf{F}_p^{(n)}\in\mathbb{R}^{B\times1\times C}$ and non-target prompt feature $\mathbf{F}_{n}^{(n)}\in\mathbb{R}^{B\times1\times C}$ in the $n$-th frame. During tracking, target prompts are sequentially written into the Memory Bank. Subsequently, the causal decoupling loss constrains independence between $\mathbf{F}_p^{(n)}$ and $\mathbf{F}_{n}^{(n)}$ to reduce non-target information in the target representation.
\subsection{Causal Decoupling Objective}
As shown in Fig.~\ref{fig:3}(b), approximating conditional independence between target and non-target factors, we define the causal decoupling loss using feature orthogonality constraint:
\begin{equation}
\mathcal{L}_{\mathrm{CD}}=\frac{\lambda_{\mathrm{CD}}}{N_s}\sum_{n=1}^{N_s}(1-\cos(\mathbf{F}_p^{(n)},\mathbf{F}_z^{(1)})+|\cos(\mathbf{F}_p^{(n)},\mathbf{F}_{n}^{(n)})|),
\end{equation}
where $\lambda_{\mathrm{CD}}=0.1$, and $\mathbf{F}_z^{(1)}$ denotes the spatially pooled feature of the first-frame template. Minimizing $\mathcal{L}_{\mathrm{CD}}$ reduces the influence of non-target factors.

During training, the classification task adopts Focal Loss \cite{law2018cornernet} (denoted as $\mathcal{L}_{\mathrm{cls}}$), and the bounding box regression adopts L1 Loss and GIoU Loss \cite{rezatofighi2019giou} (denoted as $\mathcal{L}_{L1}$ and $\mathcal{L}_{\mathrm{GIoU}}$, respectively). The final optimization objective is defined as:
\begin{align} 
\mathcal{L}=\mathcal{L}_{\mathrm{cls}}+\lambda_1\mathcal{L}_{L1}+\lambda_2\mathcal{L}_{\mathrm{GIoU}}+\mathcal{L}_{\mathrm{CD}},
\end{align}
where $\lambda_1$ and $\lambda_2$ follow the default settings.

\begin{table}[t]
\centering
\setlength{\tabcolsep}{2.5pt}
\small
\begin{tabular}{l c c c c c}
\toprule
\textbf{Method} & \textbf{AUC} & \textbf{SR0.5} & \textbf{SR0.75} & \textbf{Pre} & \textbf{PreN} \\
\midrule
SiamRPN \cite{Li_2018_CVPR} & 38.9 & 49.5 & 22.3 & 56.7 & 50.1 \\
DiMP \cite{bhat2019dimp} & 47.3 & 60.7 & 31.6 & 69.8 & 57.1 \\
OSTrack \cite{ye2022ostrack} & 55.1 & 69.6 & 44.1 & 73.3 & 68.8 \\
SGDViT \cite{yao2023sgdvit} & 38.1 & 50.2 & 22.8 & 54.4 & 52.1 \\
ZoomTrack \cite{kou2023zoomtrack} & 53.3 & 67.7 & 40.4 & 72.3 & 66.7 \\
ODTrack \cite{zheng2024odtrack} & 52.7 & 67.3 & 38.8 & 71.3 & 66.2 \\
DSATrack \cite{zhou2025dsatrack} & 56.6 & 71.5 & 46.8 & 74.4 & 71.8 \\
MambaLCT \cite{li2025mambalct} & 57.4 & 72.1 & 48.9 & 74.9 & 72.4 \\
UNTrack \cite{Qin_2025_CVPR} & 59.7 & 75.8 & 46.2 & 79.2 & 74.8 \\
\midrule
\rowcolor{gray!20}
\textbf{STS-CD} & \textbf{63.8} & \textbf{80.2} & \textbf{54.3} & \textbf{83.1} & \textbf{80.0} \\
\bottomrule
\end{tabular}
\caption{Comparison with state-of-the-art trackers on the MUST dataset. The best results are shown in \textbf{bold}.}
\label{tab:1}
\end{table}

\begin{figure}[t]
\centering
\includegraphics[width=1.0\columnwidth]{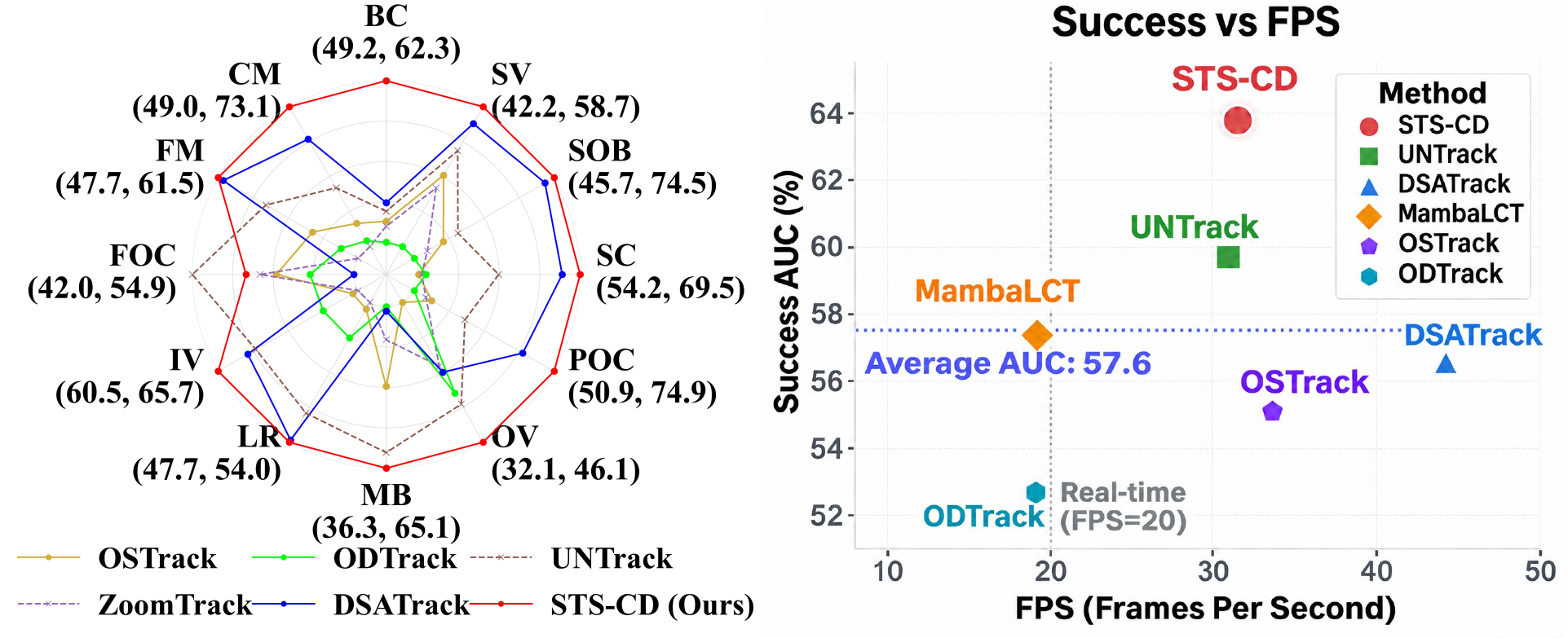}
\caption{Attribute-based evaluation and speed analysis on MUST. The left radar chart presents Success, while the right compares AUC and FPS among different methods. STS-CD achieves advantages in most challenging attributes and maintains high inference efficiency.}
\label{fig:5}
\end{figure}
\section{Experiments and Analysis}

\begin{table*}[t]
\centering
\setlength{\tabcolsep}{3.9pt} 
\small 
\begin{tabular}{ll c cc cc cc cc cc}
\toprule
\textbf{Type} & \textbf{Method} & \textbf{Source} & \multicolumn{2}{c}{\textbf{DTB70}} & \multicolumn{2}{c}{\textbf{UAVDT}} & \multicolumn{2}{c}{\textbf{VisDrone}} & \multicolumn{2}{c}{\textbf{UAV123}} & \multicolumn{2}{c}{\textbf{Avg}} \\
& & & \textbf{Prec} & \textbf{Succ} & \textbf{Prec} & \textbf{Succ} & \textbf{Prec} & \textbf{Succ} & \textbf{Prec} & \textbf{Succ} & \textbf{Prec} & \textbf{Succ} \\
\midrule
\multirow{5}{*}{DCF-based}
& KCF \cite{henriques2015kcf} & TPAMI2015 & 46.8 & 28.0 & 57.1 & 29.0 & 68.5 & 41.3 & 52.3 & 33.1 & 56.2 & 32.9 \\
& fDSST \cite{danelljan2017srdcf} & TPAMI2017 & 53.4 & 35.7 & 66.6 & 38.3 & 69.8 & 51.0 & 58.3 & 40.5 & 62.0 & 41.4 \\
& ECO\_HC \cite{danelljan2017eco} & CVPR2017 & 63.5 & 44.8 & 69.4 & 41.6 & 80.8 & 58.1 & 71.0 & 49.6 & 71.2 & 48.5 \\
& STRCF \cite{li2018strcf} & CVPR2018 & 64.9 & 43.7 & 62.9 & 41.1 & 77.8 & 56.7 & 65.9 & 45.7 & 67.9 & 46.8 \\
& RACF \cite{li2021residue} & PR2021 & 72.6 & 50.5 & 77.3 & 49.4 & 83.4 & 60.0 & 70.2 & 47.7 & 75.9 & 51.9 \\
\midrule
\multirow{6}{*}{CNN-based}
& HiFT \cite{cao2021hift} & ICCV2021 & 80.2 & 59.4 & 65.2 & 47.5 & 71.9 & 52.6 & 78.7 & 59.0 & 74.0 & 54.6 \\
& P-SiamFC++ \cite{wang2022rank} & ICME2022 & 80.3 & 60.4 & 80.7 & 56.6 & 80.1 & 58.5 & 74.5 & 48.9 & 78.9 & 56.1 \\
& TCTrack \cite{cao2022tctrack} & CVPR2022 & 81.1 & 61.9 & 69.1 & 50.4 & 77.6 & 57.7 & 77.3 & 60.4 & 76.3 & 57.6 \\
& TCTrack++ \cite{cao2023tctrackpp} & TPAMI2023 & 80.4 & 61.7 & 72.5 & 53.2 & 80.8 & 60.3 & 74.4 & 58.8 & 77.0 & 58.5 \\
& DRCI \cite{zeng2023contrastive} & ICME2023 & 81.4 & 61.8 & 84.0 & 59.0 & 83.4 & 60.0 & 76.7 & 59.7 & 81.4 & 60.1 \\
& PRL-Track \cite{fu2024progressive} & IROS2024 & 79.5 & 60.6 & 73.1 & 53.5 & 72.6 & 53.8 & 79.1 & 59.3 & 76.1 & 56.8 \\
\midrule
\multirow{6}{*}{ViT-based}
& AVTrack \cite{AVTrack2024} & ICML2024 & 84.9 & 65.7 & 81.4 & 59.5 & 84.8 & 63.7 & 82.2 & 65.1 & 83.3 & 63.5 \\
& ORTrack \cite{Wu_2025_CVPR} & CVPR2025 & 86.2 & 66.4 & 83.4 & 60.1 & \textbf{88.6} & 66.8 & 84.3 & 66.4 & 85.6 & 64.9 \\
& DSATrack \cite{zhou2025dsatrack} & NeurIPS2025 & 91.2 & 70.6 & \textbf{88.1} & 66.3 & 87.1 & 67.0 & 90.2 & 69.4 & 89.2 & 68.3 \\
& EATrack \cite{yang2026eatrack} & CVPR2026 & 85.3 & 66.2 & 81.8 & 60.0 & 85.6 & 65.0 & 88.1 & 66.9 & 85.2 & 64.5 \\
& OCTrack \cite{Zhang_2026_CVPR} & CVPR2026 & 85.7 & 66.0 & 85.0 & 63.0 & 88.5 & 67.0 & 84.9 & 66.9 & 86.0 & 65.7 \\
\rowcolor{gray!20}
& \textbf{STS-CD} & \textbf{Ours} & \textbf{91.4} & \textbf{70.9} & 87.4 & \textbf{66.5} & 87.2 & \textbf{67.2} & \textbf{91.2} & \textbf{69.6} & \textbf{89.3} & \textbf{68.6} \\
\bottomrule
\end{tabular}
\caption{Comparison on four UAV datasets. The best results are highlighted in \textbf{bold}.}
\label{tab:2}
\end{table*}
\subsection{Implementation Details}
STS-CD adopts ViT-B \cite{dosovitskiy2021vit} as the backbone and uses MAE \cite{he2022mae} for initialization. UNTrack serves as the baseline model. During training on the MUST dataset \cite{Qin_2025_CVPR}, the parameter-reconstructed ViT-CE model \cite{Qin_2025_CVPR} is adopted, where RGB pre-trained parameters are extended to the MSI task via interpolation. The model is trained with AdamW for 50 epochs, with a learning rate of $10^{-4}$, search region and template sizes of $384\times384$ and $192\times192$, respectively, and the learning rate is decayed by a factor of 10 at epoch 30.

To evaluate generalization, we conduct joint training on TrackingNet \cite{muller2018trackingnet}, GOT-10k \cite{huang2021got10k}, LaSOT \cite{fan2019lasot}, and COCO \cite{lin2014coco}. This stage loads RGB pre-trained parameters, with template and search region sizes set to $128\times128$ and $256\times256$, respectively. Training consists of two stages: the first stage trains with 3 templates for 300 epochs, using a learning rate of $10^{-4}$ decayed by a factor of 10 at epoch 240, and the second stage fine-tunes for 50 epochs with AdamW.

\begin{figure}[t]
\centering
\includegraphics[width=1.0\columnwidth]{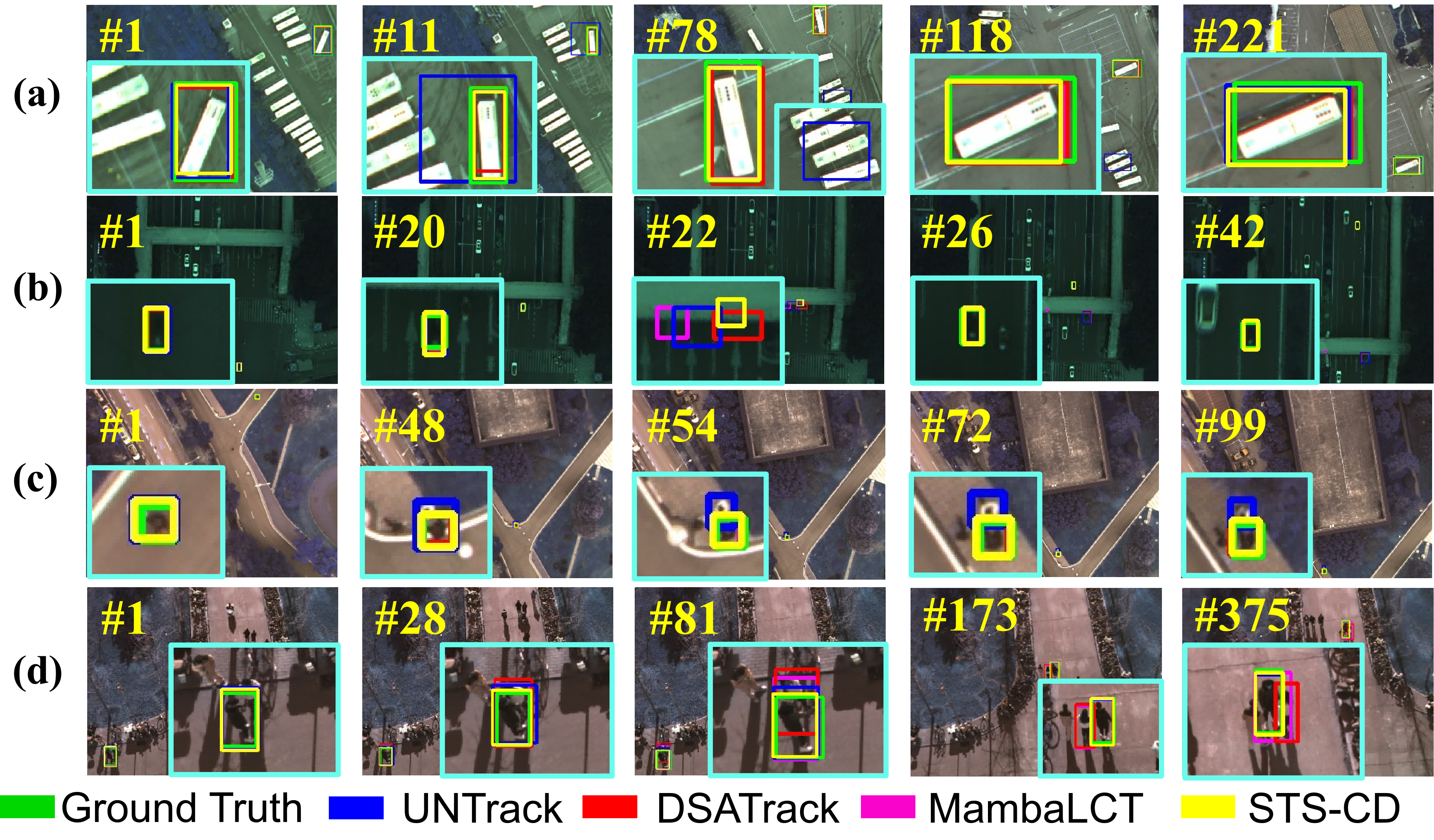}
\caption{Qualitative tracking comparison on four representative sequences of MUST.}
\label{fig:6}
\end{figure}
\subsection{State-of-the-Art Comparisons}
\paragraph{MUST Dataset}
We compare the proposed STS-CD with state-of-the-art trackers on the MUST dataset. As shown in Table~\ref{tab:1}, STS-CD achieves the best performance on all evaluation metrics. Compared with the baseline UNTrack, STS-CD improves AUC by 4.1 percentage points and SR0.75 by 8.1 percentage points, demonstrating its effectiveness in improving target localization accuracy in complex UAV scenarios. Compared with other tracking methods, STS-CD also achieves clear advantages, indicating its ability to maintain stable target representations in multispectral UAV scenarios.
\paragraph{Attribute-based Evaluation and Speed Analysis}
To evaluate the tracking performance of STS-CD in complex scenarios, we compare it on 12 attributes of the MUST dataset. As shown in Fig.~\ref{fig:5}, STS-CD achieves the best or competitive performance on most attributes, especially in interference scenarios such as similar color (SC) and similar objects (SOB). Meanwhile, STS-CD improves AUC while maintaining high FPS, achieving a balance between accuracy and efficiency.

To demonstrate the tracking performance of STS-CD in complex UAV multispectral scenarios, we select camera motion (CM), full occlusion (FOC), low resolution (LR), and out-of-view (OV) for qualitative comparison. As shown in Fig.~\ref{fig:6}(a), in the camera motion scenario, targets with similar appearances cause identity confusion. UNTrack produces localization deviation, while STS-CD maintains stable tracking. In other scenarios, STS-CD also achieves leading results.

\begin{table}[t]
\centering
\small  
\begin{tabular}{p{2.2cm} c c c c c}
\toprule
\textbf{Setting} & \textbf{AUC} & \textbf{SR0.5} & \textbf{SR0.75} & \textbf{Pre} & \textbf{PreN} \\
\midrule
Baseline                  & 59.7 & 75.8 & 46.2 & 79.2 & 74.8 \\
+ SCSM                    & 63.7 & 79.9 & \textbf{55.2} & 82.9 & \textbf{80.1} \\
+ CDPG*                   & 61.4 & 77.7 & 50.9 & 81.0 & 76.6 \\
\rowcolor{gray!20}
STS-CD (Ours)   & \textbf{63.8} & \textbf{80.2} & 54.3 & \textbf{83.1} & 80.0 \\
\bottomrule
\end{tabular}
\caption{Ablation study of SCSM and CDPG*. Best results are in \textbf{bold}.}
\label{tab:3}
\end{table}
\begin{table}[t]
\centering
\small  
\begin{tabular}{p{2.2cm} c c c c c}
\toprule
\textbf{Setting} & \textbf{AUC} & \textbf{SR0.5} & \textbf{SR0.75} & \textbf{Pre} & \textbf{PreN} \\
\midrule
Baseline                      & 59.7 & 75.8 & 46.2 & 79.2 & 74.8 \\
+ CDPG                        & 62.6 & 78.9 & 52.1 & 82.3 & 78.0 \\
+ CDPG + $\mathcal{L}_{\mathrm{CD}}$               & 61.4 & 77.7 & 50.9 & 81.0 & 76.6 \\
+ SCSM + CDPG                 & 62.9 & 78.9 & 53.4 & 82.0 & 79.3 \\
\rowcolor{gray!20}
STS-CD (Ours)         & \textbf{63.8} & \textbf{80.2} & \textbf{54.3} & \textbf{83.1} & \textbf{80.0} \\
\bottomrule
\end{tabular}
\caption{Ablation study for causal decoupling loss ($\mathcal{L}_{\mathrm{CD}}$). Best results are in \textbf{bold}.}
\label{tab:4}
\end{table}
\paragraph{Comparison on Other UAV Datasets} As shown in Table~\ref{tab:2}, we evaluate STS-CD on four UAV datasets, including DTB70 \cite{li2017uav}, UAVDT \cite{du2018uavdt}, VisDrone2019 \cite{wen2019visdrone}, and UAV123 \cite{mueller2016uav123}. STS-CD achieves excellent performance across datasets, obtaining the best results on DTB70 and UAV123, while maintaining comparable to or superior performance to existing methods on UAVDT and VisDrone2019. These results verify STS-CD’s effectiveness.
\subsection{Ablation Study}

\begin{figure}[t]
\centering
\includegraphics[width=\columnwidth]{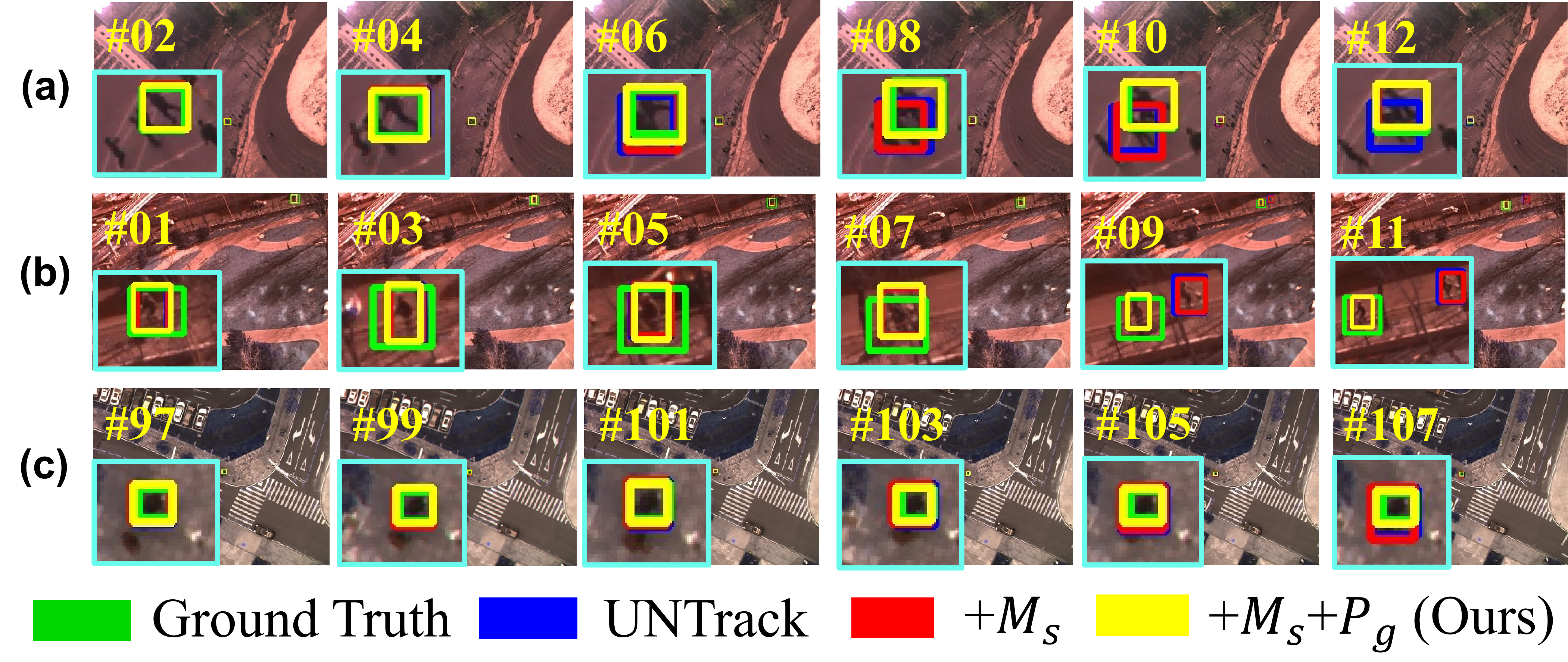}
\caption{Visual comparison of results for ablation models on three challenging scenarios. Results show that the spatially calibrated semantic mediator alleviates tracking drift.}
\label{fig:7}
\end{figure}
\begin{table}[t]
\centering
\small  
\begin{tabular}{p{2.3cm} c c c c c}
\toprule
\textbf{Mediator Setting} & \textbf{AUC} & \textbf{SR0.5} & \textbf{SR0.75} & \textbf{Pre} & \textbf{PreN} \\
\midrule
Only $M_s$ & 61.4 & 77.2 & 52.6 & 80.6 & 76.8 \\
+ Learnable $\mathbf{D}_g$ & 61.3 & 77.3 & 52.8 & 79.8 & 77.6 \\
\rowcolor{gray!20} 
+ Fixed $\mathbf{D}_g$ (Ours) & \textbf{63.7} & \textbf{79.9} & \textbf{55.2} & \textbf{82.9} & \textbf{80.1} \\
\bottomrule
\end{tabular}
\caption{Ablation study of components within the SCSM module. Best results are in \textbf{bold}.}
\label{tab:5}
\end{table}

\begin{table}[t]
\centering
\small  
\begin{tabular}{p{2.2cm} c c c c c}
\toprule
\textbf{Num. of $\mathcal{K}$} & \textbf{AUC} & \textbf{SR0.5} & \textbf{SR0.75} & \textbf{Pre} & \textbf{PreN} \\
\midrule
w/o SCSM & 59.7 & 75.8 & 46.2 & 79.2 & 74.8 \\
$\mathcal{K}=16$ & 62.9 & 78.8 & 53.8 & 82.0 & 79.1 \\
$\mathcal{K}=32$ & 63.2 & 79.2 & 53.7 & 82.5 & 78.6 \\
\rowcolor{gray!20}
$\mathcal{K}=64$ (Ours) & \textbf{63.7} & \textbf{79.9} & \textbf{55.2} & \textbf{82.9} & \textbf{80.1} \\
\bottomrule
\end{tabular}
\caption{Ablation study on the number of semantic prototypes $\mathcal{K}$ in the learnable dictionary $\mathbf{D}_s$ of SCSM. The best results are highlighted in \textbf{bold}.}
\label{tab:6}
\end{table}
\begin{table}[t]
\centering
\small  
\begin{tabular}{p{2.2cm} c c c c c}  
\toprule
\textbf{Split Setting} & \textbf{AUC} & \textbf{SR0.5} & \textbf{SR0.75} & \textbf{Pre} & \textbf{PreN} \\
\midrule
Baseline & 59.7 & 75.8 & 46.2 & 79.2 & 74.8 \\
+ gate split & 61.5 & 77.7 & 52.1 & 80.6 & 77.1 \\
\rowcolor{gray!20}
+ half split (Ours) & \textbf{62.5} & \textbf{78.5} & \textbf{53.5} & \textbf{81.2} & \textbf{78.5} \\
\bottomrule
\end{tabular}
\caption{Ablation of channel split strategy on MUST. Best results are in \textbf{bold}.}
\label{tab:7}
\end{table}
To validate the effectiveness of each proposed module, we conduct systematic ablation studies on the MUST dataset. All variants are trained with identical hyperparameter settings. The results are reported in Table~\ref{tab:3}. Here, CDPG* denotes the complete CDPG module with causal decoupling loss.
\paragraph{Effectiveness of SCSM and CDPG*}To analyze the contribution of each core module, we design ablation experiments as shown in Table~\ref{tab:3}. The results show that individually introducing SCSM or CDPG* improves the baseline performance, where SCSM provides significant improvement. By combining both modules, STS-CD achieves the competitive performance, validating the complementarity between the proposed modules and the effectiveness of the framework.
\paragraph{Effectiveness of Causal Decoupling Optimization}To analyze the role of components within CDPG*, we conduct ablation experiments as shown in Table~\ref{tab:4}. The results show that introducing CDPG alone achieves stable performance improvement, but directly adding $\mathcal{L}_{\mathrm{CD}}$ without the stable target representation provided by SCSM brings no additional gain, indicating that the causal decoupling loss is difficult to fully optimize in feature spaces affected by confounding factors. When SCSM and CDPG are jointly applied, the complete STS-CD achieves the best performance, demonstrating the synergy between SCSM and CDPG.
\paragraph{Effectiveness of the Spatial Prior}
To analyze the roles of the semantic mediator and spatial calibration prior in SCSM, we conduct quantitative and qualitative ablations. As shown in Table~\ref{tab:5}, introducing the semantic mediator $M_s$ generated from the semantic representation $\mathbf{D}_s$ improves tracking performance, while further incorporating the spatial calibration prior $P_g$ constructed from the geometric prior map $\mathbf{D}_g$ brings additional improvements. The center-position Gaussian mask-based $\mathbf{D}_g$ (fixed) achieves the best performance, verifying the importance of spatial information for instance-level target discrimination. As shown in Fig.~\ref{fig:7}, in cross-frame tracking scenarios under Similar Object, Background Clutter, and Scale Variation attributes, the spatial calibration prior $P_g$ leverages spatial constraints to reduce identity confusion and achieve stable target localization.
\paragraph{Effectiveness of the Number of Semantic Prototypes}
To verify the effectiveness of the semantic prototype dictionary in SCSM, we analyze the impact of the number of semantic prototypes $\mathcal{K}$ on model performance. As shown in Table~\ref{tab:6}, most evaluation metrics improve as the number of semantic prototypes increases, indicating that richer semantic prototypes provide semantic priors for targets. The best performance is achieved when $\mathcal{K}=64$.
\paragraph{Effectiveness of Memory Injection Strategy}
To verify the effectiveness of the historical information injection strategy in Memory Injection, we compare different fusion methods. As shown in Table~\ref{tab:7}, introducing Memory Injection consistently improves the Baseline performance, indicating that historical information enhances target representations. Among them, fixed half-channel injection achieves the best results, while learnable gate adjustment provides no further improvement, suggesting that stable injection of historical debiased information facilitates temporal information utilization.
\section{Conclusion}
In this paper, we revisit the target identity confusion problem in UAV object tracking from a causal perspective and propose a Spatio-Temporal Semantic Causal Deconfounding framework (STS-CD). By addressing semantic-spatial confounding in the current frame and suppressing residual temporal interference in historical information, STS-CD achieves target feature refinement and more robust target representations. Extensive experiments demonstrate that STS-CD achieves superior performance and stronger robustness on multiple UAV tracking benchmarks. Future work will explore more efficient causal modeling strategies and extend the proposed framework to broader visual tracking tasks.
\section{Acknowledgments}
This work was supported in part by the National Natural Science Foundation of China under Grant Nos. 62676414, 62671592, 62602671 and 62172417.
\bibliography{STS-CD} 

@inproceedings{bonatti2019aerial,
  author={Bonatti, Rogerio and Ho, Cherie and Wang, Wenshan and Choudhury, Sanjiban and Scherer, Sebastian},
  booktitle={IROS}, 
  title={Towards a Robust Aerial Cinematography Platform: Localizing and Tracking Moving Targets in Unstructured Environments}, 
  year={2019},
  volume={},
  number={},
  pages={229--236},
  doi={10.1109/IROS40897.2019.8968163}}

@article{karaduman2019uav,
author = {Karaduman, M\"{u}cahit and \c{C}\i{}nar, Ahmet and Eren, Haluk},
title = {UAV Traffic Patrolling via Road Detection and Tracking in Anonymous Aerial Video Frames},
year = {2019},
issue_date = {August    2019},
publisher = {Kluwer Academic Publishers},
address = {USA},
volume = {95},
number = {2},
issn = {0921-0296},
url = {https://doi.org/10.1007/s10846-018-0954-x},
doi = {10.1007/s10846-018-0954-x},
journal = {J. Intell. Robotics Syst.},
month = aug,
pages = {675--690},
numpages = {16}}

@article{li2024tatrack,
  author={Li, Shuiwang and Yang, Xiangyang and Wang, Xucheng and Zeng, Dan and Ye, Hengzhou and Zhao, Qijun},
  journal={IEEE Transactions on Geoscience and Remote Sensing}, 
  title={Learning Target-Aware Vision Transformers for Real-Time UAV Tracking}, 
  year={2024},
  volume={62},
  number={},
  pages={1--18},
  doi={10.1109/TGRS.2024.3417400}}

@inproceedings{zhang2025dlst,
  author={Zhang, Jiahao and Wei, Yixin and Zhang, Jinli and Jiang, Zongli and Yu, Peiwen and Ma, Yufei and Jin, Runan},
  booktitle={CVPRW}, 
  title={DLST: Dual-Template Co-Evolution Learning for Robust Long-Term Drone Tracking in Dynamic Environments}, 
  year={2025},
  volume={},
  number={},
  pages={6643--6651},
  doi={10.1109/CVPRW67362.2025.00661}}

@article{liang2026spatial,
  author={Liang, Yingqin and Liu, Qiao and Tian, Chunwei and Xi, Yue and Chen, Rui and Yuan, Di and Chang, Xiaojun and He, Zhenyu},
  journal={IEEE Transactions on Consumer Electronics}, 
  title={Spatial Context-Aware UAV Target Tracking for Consumer Electronics}, 
  year={2026},
  volume={72},
  number={1},
  pages={546--557},
  doi={10.1109/TCE.2025.3645235}}

@inproceedings{cao2022tctrack,
  author={Cao, Ziang and Huang, Ziyuan and Pan, Liang and Zhang, Shiwei and Liu, Ziwei and Fu, Changhong},
  booktitle={CVPR}, 
  title={TCTrack: Temporal Contexts for Aerial Tracking}, 
  year={2022},
  volume={},
  number={},
  pages={14778--14788},
  doi={10.1109/CVPR52688.2022.01438}}

@misc{yang2026eatrack,
      title={Dual-branch Distilled Transformer for Efficient Asymmetric UAV Tracking}, 
      author={Hongtao Yang and Bineng Zhong and Qihua Liang and Yaozong Zheng and Xiantao Hu and Yuanliang Xue and Shuxiang Song},
      year={2026},
      eprint={2605.28018},
      archivePrefix={arXiv},
      primaryClass={cs.CV},
      url={https://arxiv.org/abs/2605.28018}}

@inproceedings{li2020autotrack,
  author={Li, Yiming and Fu, Changhong and Ding, Fangqiang and Huang, Ziyuan and Lu, Geng},
  booktitle={CVPR}, 
  title={AutoTrack: Towards High-Performance Visual Tracking for UAV With Automatic Spatio-Temporal Regularization}, 
  year={2020},
  volume={},
  number={},
  pages={11920--11929},
  doi={10.1109/CVPR42600.2020.01194}}

@article{yuan2024mttrack,
  author={Yuan, Xiaoying and Xu, Tingfa and Liu, Xincong and Wang, Ying and Qin, Haolin and Fang, Yuqiang and Li, Jianan},
  journal={IEEE Transactions on Circuits and Systems for Video Technology}, 
  title={Multi-Step Temporal Modeling for UAV Tracking}, 
  year={2024},
  volume={34},
  number={8},
  pages={7216--7230},
  doi={10.1109/TCSVT.2024.3375366}}

@book{pearl2016primer,
  author    = {J. Pearl and M. Glymour and N. P. Jewell},
  title     = {Causal Inference in Statistics: A Primer},
  publisher = {John Wiley \& Sons},
  address   = {Hoboken, NJ, USA},
  year      = {2016}
}

@book{pearl2018bookofwhy,
  author    = {J. Pearl and D. Mackenzie},
  title     = {The Book of Why},
  publisher = {Basic Books},
  address   = {New York, NY, USA},
  year      = {2018}
}

@article{yang2023deconfounded,
  author={Yang, Xu and Zhang, Hanwang and Cai, Jianfei},
  journal={IEEE Transactions on Pattern Analysis and Machine Intelligence}, 
  title={Deconfounded Image Captioning: A Causal Retrospect}, 
  year={2023},
  volume={45},
  number={11},
  pages={12996--13010},
  doi={10.1109/TPAMI.2021.3121705}}

@inproceedings{liu2025ceres,
title={Robust Egocentric Referring Video Object Segmentation via Dual-Modal Causal Intervention},
author={Haijing Liu and Zhiyuan Song and Hefeng Wu and Tao Pu and Keze Wang and Liang Lin},
booktitle={NeurIPS},
year={2025},
url={https://openreview.net/forum?id=z9xyREqxzq}}

@inproceedings{cao2021siamapn,
  author={Cao, Ziang and Fu, Changhong and Ye, Junjie and Li, Bowen and Li, Yiming},
  booktitle={IROS}, 
  title={SiamAPN++: Siamese Attentional Aggregation Network for Real-Time UAV Tracking}, 
  year={2021},
  volume={},
  number={},
  pages={3086--3092},
  doi={10.1109/IROS51168.2021.9636309}}

@inproceedings{jiang2025siamdsf,
  author={Jiang, Zhengye and Li, Tianping},
  booktitle={CSCWD}, 
  title={SiamDSF: An Improved Siamese Network Based on Deep and Shallow Feature Fusion for Target Tracking}, 
  year={2025},
  volume={},
  number={},
  pages={582--587},
  doi={10.1109/CSCWD64889.2025.11033660}}

@article{Chen_2023_TPAMI,
  author={Chen, Xin and Yan, Bin and Zhu, Jiawen and Lu, Huchuan and Ruan, Xiang and Wang, Dong},
  journal={IEEE Transactions on Pattern Analysis and Machine Intelligence}, 
  title={High-Performance Transformer Tracking}, 
  year={2023},
  volume={45},
  number={7},
  pages={8507--8523},
  doi={10.1109/TPAMI.2022.3232535}}

@inproceedings{ye2022ostrack,
  title={Joint Feature Learning and Relation Modeling for Tracking: A One-Stream Framework},
  author={Botao Ye and Hong Chang and Bingpeng Ma and S. Shan},
  booktitle={ECCV},
  pages = {341--357},
  year={2022},
  url={https://api.semanticscholar.org/CorpusID:247618649}}

@inproceedings{Zhang_2026_CVPR,
    author    = {Zhang, Jian and Yu, Xincheng and Lin, Yi},
    title     = {Rethinking Occlusion Modeling for UAV Tracking},
    booktitle = {CVPR},
    month     = {June},
    year      = {2026},
    pages     = {13563--13573}}

@inproceedings{Qin_2025_CVPR,
  author={Qin, Haolin and Xu, Tingfa and Li, Tianhao and Chen, Zhenxiang and Feng, Tao and Li, Jianan},
  booktitle={CVPR}, 
  title={MUST: The First Dataset and Unified Framework for Multispectral UAV Single Object Tracking}, 
  year={2025},
  volume={},
  number={},
  pages={16882--16891},
  doi={10.1109/CVPR52734.2025.01573}}

@inproceedings{liu2022ciic,
  author={Liu, Bing and Wang, Dong and Yang, Xu and Zhou, Yong and Yao, Rui and Shao, Zhiwen and Zhao, Jiaqi},
  booktitle={CVPR}, 
  title={Show, Deconfound and Tell: Image Captioning with Causal Inference}, 
  year={2022},
  volume={},
  number={},
  pages={18020--18029},
  doi={10.1109/CVPR52688.2022.01751}}

@misc {li2025cauvis,
  title={Towards Single-Source Domain Generalized Object Detection via Causal Visual Prompts},
  author={Chen Li and Huiying Xu and Changxin Gao and Zeyu Wang and Yun Liu and Xinzhong Zhu},
  eprint = {2510.19487},
  archivePrefix = {arXiv},
  primaryClass = {cs.CV},
  year={2025},
  volume={abs/2510.19487},
  url={https://api.semanticscholar.org/CorpusID:282272819}}

@inproceedings{zang2023discovering,
  author={Zang, Chuanqi and Wang, Hanqing and Pei, Mingtao and Liang, Wei},
  booktitle={CVPR}, 
  title={Discovering the Real Association: Multimodal Causal Reasoning in Video Question Answering}, 
  year={2023},
  volume={},
  number={},
  pages={19027--19036},
  doi={10.1109/CVPR52729.2023.01824}}

@misc{tang2026causalvad,
      title={CausalVAD: De-confounding End-to-End Autonomous Driving via Causal Intervention}, 
      author={Jiacheng Tang and Zhiyuan Zhou and Zhuolin He and Jia Zhang and Kai Zhang and Jian Pu},
      year={2026},
      eprint={2603.18561},
      archivePrefix={arXiv},
      primaryClass={cs.CV},
      url={https://arxiv.org/abs/2603.18561}, }

@inproceedings {zheng2024odtrack, title={ODTrack: Online Dense Temporal Token Learning for Visual Tracking}, volume={}, url={https://ojs.aaai.org/index.php/AAAI/article/view/28591}, DOI={10.1609/aaai.v38i7.28591}, number={7}, author={Zheng, Yaozong and Zhong, Bineng and Liang, Qihua and Mo, Zhiyi and Zhang, Shengping and Li, Xianxian}, booktitle = {AAAI}, year={2024}, month={Mar}, pages={7588--7596} }

@inproceedings {li2025mambalct, title={MambaLCT: Boosting Tracking via Long-term Context State Space Model}, volume={}, url={https://ojs.aaai.org/index.php/AAAI/article/view/32528}, DOI={10.1609/aaai.v39i5.32528}, number={5}, author={Li, Xiaohai and Zhong, Bineng and Liang, Qihua and Li, Guorong and Mo, Zhiyi and Song, Shuxiang}, booktitle = {AAAI}, year={2025}, month={Apr}, pages={4986--4994} }

@misc{chen2026robustvisrag,
      title={RobustVisRAG: Causality-Aware Vision-Based Retrieval-Augmented Generation under Visual Degradations}, 
      author={{I-Hsiang Chen} and Yu-Wei Liu and Tse-Yu Wu and Yu-Chien Chiang and Jen-Chien Yang and Wei-Ting Chen},
      year={2026},
      eprint={2602.22013},
      archivePrefix={arXiv},
      primaryClass={cs.CV},
      url={https://arxiv.org/abs/2602.22013}, }

@inproceedings{law2018cornernet,
author = {Law, Hei and Deng, Jia},
title = {CornerNet: Detecting Objects as Paired Keypoints},
booktitle = {ECCV},
month = {September},
year = {2018}}

@inproceedings{rezatofighi2019giou,
  author={Rezatofighi, Hamid and Tsoi, Nathan and Gwak, JunYoung and Sadeghian, Amir and Reid, Ian and Savarese, Silvio},
  booktitle={CVPR}, 
  title={Generalized Intersection Over Union: A Metric and a Loss for Bounding Box Regression}, 
  year={2019},
  volume={},
  number={},
  pages={658--666},
  doi={10.1109/CVPR.2019.00075}}

@inproceedings{
dosovitskiy2021vit,
title={An Image is Worth 16x16 Words: Transformers for Image Recognition at Scale},
author={Alexey Dosovitskiy and Lucas Beyer and Alexander Kolesnikov and Dirk Weissenborn and Xiaohua Zhai and Thomas Unterthiner and Mostafa Dehghani and Matthias Minderer and Georg Heigold and Sylvain Gelly and Jakob Uszkoreit and Neil Houlsby},
booktitle={ICLR},
year={2021},
url={https://openreview.net/forum?id=YicbFdNTTy}}

@inproceedings{he2022mae,
  author={He, Kaiming and Chen, Xinlei and Xie, Saining and Li, Yanghao and Dollár, Piotr and Girshick, Ross},
  booktitle={CVPR}, 
  title={Masked Autoencoders Are Scalable Vision Learners}, 
  year={2022},
  volume={},
  number={},
  pages={15979--15988},
  doi={10.1109/CVPR52688.2022.01553}}

@inproceedings{muller2018trackingnet,
author = {Muller, Matthias and Bibi, Adel and Giancola, Silvio and Alsubaihi, Salman and Ghanem, Bernard},
title = {TrackingNet: A Large-Scale Dataset and Benchmark for Object Tracking in the Wild},
booktitle = {ECCV},
month = {September},
year = {2018}}

@article{huang2021got10k,
  author={Huang, Lianghua and Zhao, Xin and Huang, Kaiqi},
  journal={IEEE Transactions on Pattern Analysis and Machine Intelligence}, 
  title={GOT-10k: A Large High-Diversity Benchmark for Generic Object Tracking in the Wild}, 
  year={2021},
  volume={43},
  number={5},
  pages={1562--1577},
  doi={10.1109/TPAMI.2019.2957464}}

@inproceedings{fan2019lasot,
  author={Fan, Heng and Lin, Liting and Yang, Fan and Chu, Peng and Deng, Ge and Yu, Sijia and Bai, Hexin and Xu, Yong and Liao, Chunyuan and Ling, Haibin},
  booktitle={CVPR}, 
  title={LaSOT: A High-Quality Benchmark for Large-Scale Single Object Tracking}, 
  year={2019},
  volume={},
  number={},
  pages={5369--5378},
  doi={10.1109/CVPR.2019.00552}}

@inproceedings{lin2014coco,
author="Lin, Tsung-Yi
and Maire, Michael
and Belongie, Serge
and Hays, James
and Perona, Pietro
and Ramanan, Deva
and Doll{\'a}r, Piotr
and Zitnick, C. Lawrence",
editor="Fleet, David
and Pajdla, Tomas
and Schiele, Bernt
and Tuytelaars, Tinne",
title="Microsoft COCO: Common Objects in Context",
booktitle="ECCV",
year="2014",
publisher="Springer International Publishing",
address="Cham",
pages="740--755",
isbn="978-3-319-10602-1"
}

@inproceedings {li2017uav, title={Visual Object Tracking for Unmanned Aerial Vehicles: A Benchmark and New Motion Models}, volume={}, doi={10.1609/aaai.v31i1.11205}, number={1}, booktitle = {AAAI}, author={Li, Siyi and Yeung, Dit-Yan}, year={2017}, month={Feb} }

@inproceedings{du2018uavdt,
author = {Du, Dawei and Qi, Yuankai and Yu, Hongyang and Yang, Yifan and Duan, Kaiwen and Li, Guorong and Zhang, Weigang and Huang, Qingming and Tian, Qi},
title = {The Unmanned Aerial Vehicle Benchmark: Object Detection and Tracking},
booktitle = {ECCV},
month = {September},
year = {2018}}

@inproceedings{wen2019visdrone,
  author={Du, Dawei and Zhu, Pengfei and Wen, Longyin and Bian, Xiao and Ling, Haibin and Hu, Qinghua and others},
  booktitle={ICCV}, 
  title={VisDrone-SOT2019: The Vision Meets Drone Single Object Tracking Challenge Results}, 
  year={2019},
  volume={},
  number={},
  pages={199--212},
  doi={10.1109/ICCVW.2019.00029}}

@inproceedings{mueller2016uav123,
author="Mueller, Matthias
and Smith, Neil
and Ghanem, Bernard",
editor="Leibe, Bastian
and Matas, Jiri
and Sebe, Nicu
and Welling, Max",
title="A Benchmark and Simulator for UAV Tracking",
booktitle="ECCV",
year="2016",
publisher="Springer International Publishing",
address="Cham",
pages="445--461",
isbn="978-3-319-46448-0"}

@article{henriques2015kcf,
  author={Henriques, João F. and Caseiro, Rui and Martins, Pedro and Batista, Jorge},
  journal={IEEE Transactions on Pattern Analysis and Machine Intelligence}, 
  title={High-Speed Tracking with Kernelized Correlation Filters}, 
  year={2015},
  volume={37},
  number={3},
  pages={583--596},
  doi={10.1109/TPAMI.2014.2345390}}

@article{danelljan2017srdcf,
  author={Danelljan, Martin and Häger, Gustav and Khan, Fahad Shahbaz and Felsberg, Michael},
  journal={IEEE Transactions on Pattern Analysis and Machine Intelligence}, 
  title={Discriminative Scale Space Tracking}, 
  year={2017},
  volume={39},
  number={8},
  pages={1561--1575},
  doi={10.1109/TPAMI.2016.2609928}}

@inproceedings{danelljan2017eco,
  author={Danelljan, Martin and Bhat, Goutam and Khan, Fahad Shahbaz and Felsberg, Michael},
  booktitle={CVPR}, 
  title={ECO: Efficient Convolution Operators for Tracking}, 
  year={2017},
  volume={},
  number={},
  pages={6931--6939},
  doi={10.1109/CVPR.2017.733}}

@inproceedings{li2018strcf,
  author={Li, Feng and Tian, Cheng and Zuo, Wangmeng and Zhang, Lei and Yang, Ming-Hsuan},
  title={Learning Spatial-Temporal Regularized Correlation Filters for Visual Tracking},
  booktitle={CVPR}, 
  year={2018},
  volume={},
  number={},
  pages={4904--4913},
  doi={10.1109/CVPR.2018.00515}}

@inproceedings{li2021residue,
  author={Li, Shuiwang and Liu, Yuting and Zhao, Qijun and Feng, Ziliang},
  booktitle={3DV}, 
  title={Learning Residue-Aware Correlation Filters and Refining Scale Estimates with the GrabCut for Real-Time UAV Tracking}, 
  year={2021},
  volume={},
  number={},
  pages={1238--1248},
  doi={10.1109/3DV53792.2021.00131}}

@inproceedings{cao2021hift,
  author={Cao, Ziang and Fu, Changhong and Ye, Junjie and Li, Bowen and Li, Yiming},
  booktitle={ICCV}, 
  title={HiFT: Hierarchical Feature Transformer for Aerial Tracking}, 
  year={2021},
  volume={},
  number={},
  pages={15437--15446},
  doi={10.1109/ICCV48922.2021.01517}}

@inproceedings{wang2022rank,
  author={Wang, Xucheng and Zeng, Dan and Zhao, Qijun and Li, Shuiwang},
  booktitle={ICME}, 
  title={Rank-Based Filter Pruning for Real-Time UAV Tracking}, 
  year={2022},
  volume={},
  number={},
  pages={1--6},
  doi={10.1109/ICME52920.2022.9859656}}

@article{cao2023tctrackpp,
  author={Cao, Ziang and Huang, Ziyuan and Pan, Liang and Zhang, Shiwei and Liu, Ziwei and Fu, Changhong},
  journal={IEEE Transactions on Pattern Analysis and Machine Intelligence}, 
  title={Towards Real-World Visual Tracking With Temporal Contexts}, 
  year={2023},
  volume={45},
  number={12},
  pages={15834--15849},
  doi={10.1109/TPAMI.2023.3307174}}

@inproceedings{zeng2023contrastive,
  author={Zeng, Dan and Zou, Mingliang and Wang, Xucheng and Li, Shuiwang},
  booktitle={ICME}, 
  title={Towards Discriminative Representations with Contrastive Instances for Real-Time UAV Tracking}, 
  year={2023},
  volume={},
  number={},
  pages={1349--1354},
  doi={10.1109/ICME55011.2023.00234}}

@inproceedings{fu2024progressive,
  author={Fu, Changhong and Lei, Xiang and Zuo, Haobo and Yao, Liangliang and Zheng, Guangze and Pan, Jia},
  booktitle={IROS}, 
  title={Progressive Representation Learning for Real-Time UAV Tracking}, 
  year={2024},
  volume={},
  number={},
  pages={5072--5079},
  doi={10.1109/IROS58592.2024.10803050}}

@inproceedings{AVTrack2024,
author = {Li, Yongxin and Liu, Mengyuan and Wu, You and Wang, Xucheng and Yang, Xiangyang and Li, Shuiwang},
title = {Learning adaptive and view-invariant vision transformer for real-time UAV tracking},
year = {2024},
booktitle = {ICML},
articleno = {1140},
numpages = {18},
location = {Vienna, Austria}}

@inproceedings{Wu_2025_CVPR,
  author={Wu, You and Wang, Xucheng and Yang, Xiangyang and Liu, Mengyuan and Zeng, Dan and Ye, Hengzhou and Li, Shuiwang},
  booktitle={CVPR}, 
  title={Learning Occlusion-Robust Vision Transformers for Real-Time UAV Tracking}, 
  year={2025},
  volume={},
  number={},
  pages={17103--17113},
  doi={10.1109/CVPR52734.2025.01594}}

@inproceedings{Li_2018_CVPR,
  author={Li, Bo and Yan, Junjie and Wu, Wei and Zhu, Zheng and Hu, Xiaolin},
  booktitle={CVPR}, 
  title={High Performance Visual Tracking with Siamese Region Proposal Network}, 
  year={2018},
  volume={},
  number={},
  pages={8971--8980},
  doi={10.1109/CVPR.2018.00935}}

@inproceedings{bhat2019dimp,
  author={Bhat, Goutam and Danelljan, Martin and Van Gool, Luc and Timofte, Radu},
  booktitle={ICCV}, 
  title={Learning Discriminative Model Prediction for Tracking}, 
  year={2019},
  volume={},
  number={},
  pages={6181--6190},
  doi={10.1109/ICCV.2019.00628}}

@inproceedings{yao2023sgdvit,
  author={Yao, Liangliang and Fu, Changhong and Li, Sihang and Zheng, Guangze and Ye, Junjie},
  booktitle={ICRA}, 
  title={SGDViT: Saliency-Guided Dynamic Vision Transformer for UAV Tracking}, 
  year={2023},
  volume={},
  number={},
  pages={3353--3359},
  doi={10.1109/ICRA48891.2023.10161487}}

@inproceedings{kou2023zoomtrack,
 author = {Kou, Yutong and Gao, Jin and Li, Bing and Wang, Gang and Hu, Weiming and Wang, Yizheng and Li, Liang},
 booktitle = {NeurIPS},
 pages = {50959--50977},
 publisher = {Curran Associates, Inc.},
 title = {ZoomTrack: Target-aware Non-uniform Resizing for Efficient Visual Tracking},
 volume = {36},
 year = {2023}
}

@inproceedings{
zhou2025dsatrack,
title={Dynamic Semantic-Aware Correlation Modeling for {UAV} Tracking},
author={Xinyu Zhou and Tongxin Pan and Lingyi Hong and Pinxue Guo and HaiJing Guo and Zhaoyu Chen and Kaixun Jiang and Wenqiang Zhang},
booktitle={NeurIPS},
year={2025},
url={https://openreview.net/forum?id=7lLnWh0otf}
}
\end{document}